\documentclass[letterpaper,journal]{IEEEtran}
\usepackage{amsmath,amssymb}
\usepackage{graphicx,capt-of}
\usepackage{array,booktabs,multirow}
\usepackage{xcolor,colortbl,tcolorbox}
\usepackage[stretch=15,shrink=25]{microtype}
\usepackage{xurl}
\usepackage[nocompress]{cite}
\usepackage[hidelinks]{hyperref}
\definecolor{mycolor_blue}{HTML}{E7EFFA}
\definecolor{mycolor_yellow}{HTML}{FFFFCC}

\begin{document}
\title{CodePlot-CoT-R1: Reinforced Mathematical Visual\\
Reasoning By Thinking with Code-Driven Images}

\author{Chengqi~Duan\IEEEauthorrefmark{1}, Kaiyue~Sun\IEEEauthorrefmark{1}, Rongyao~Fang\IEEEauthorrefmark{1},
Ke Wang,
Zhekai Chen,
Ruichuan An,\\
Yueman Feng,
Hongsheng~Li, Yi~Ma, Manyuan~Zhang\IEEEauthorrefmark{2}, Xihui~Liu\IEEEauthorrefmark{2}%
\thanks{\IEEEauthorrefmark{1}\,These authors contributed equally and share first authorship.}%
\thanks{C. Duan, K. Sun, Z. Chen, Y. Feng, Y. Ma, and X. Liu: The University of Hong Kong.\protect\\
E-mail: \{duancq24, kaiyue\}@connect.hku.hk, \{mayi, xihuiliu\}@hku.hk.}%
\thanks{R. Fang, K. Wang, and H. Li: The Chinese University of Hong Kong.}%
\thanks{R. An: Peking University. M. Zhang: Meituan.}%
\thanks{\IEEEauthorrefmark{2}\,Corresponding authors: Manyuan Zhang and Xihui Liu.}}

\newsavebox{\teaserbox}
\begin{lrbox}{\teaserbox}%
\begin{minipage}{\textwidth}
    \centering
    \includegraphics[width=\linewidth,trim=0 16bp 0 10bp,clip]{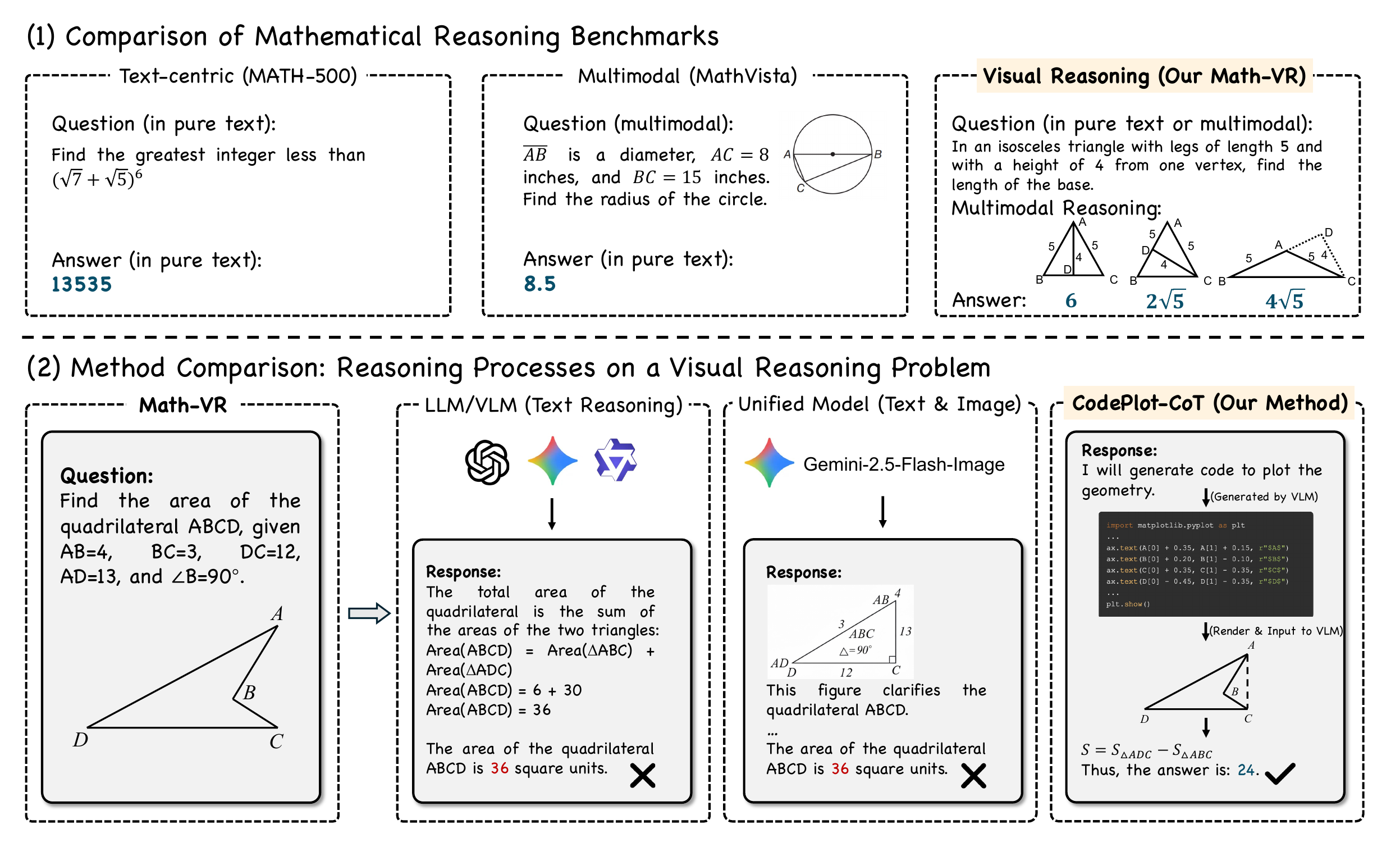}
    \captionof{figure}{(1) Math-VR requires visual reasoning even when the input is text only. (2) On the same geometry problem, text-only reasoning and direct image generation fail, while CodePlot-CoT constructs the diagram with code and finds the correct area.}
    \label{fig:teaser}
\end{minipage}%
\end{lrbox}

\IEEEaftertitletext{\vspace{-1.5\baselineskip}\noindent\usebox{\teaserbox}\par\medskip}
\maketitle

\begin{abstract}
Mathematical reasoning often requires visual constructions, such as auxiliary lines or function plots. Text-only reasoning cannot directly inspect these constructions, while generating images in pixel space offers limited control over geometric relationships. We present CodePlot-CoT-R1, a framework that interleaves mathematical reasoning with executable plotting code. The model observes each rendered figure before continuing its derivation. We construct Math-VR, a bilingual dataset and benchmark with 89,075 distinct problems, and develop MatplotCode to convert diagrams into plotting scripts for supervised fine-tuning. Supervised models tend to reproduce the plotting habits of their training examples, even when a diagram is unnecessary. To encourage exploration without compromising code reliability, we introduce Decoupled Group Relative Policy Optimization. It assigns separate gradient weights and regularization strengths to reasoning and code, and uses figure quality to guide code generation alongside mathematical correctness. On Math-VR, overall answer accuracy rises from 22.1\% for the supervised model to 26.3\% for CodePlot-CoT-R1. On the text-only subset, CodePlot-CoT-R1 outperforms the base model by 25.8 percentage points. It also improves accuracy on MathVision-mini and GSM8K while plotting less often.

\end{abstract}
\IEEEpeerreviewmaketitle

\section{Introduction}
\IEEEPARstart{H}{uman} problem-solving naturally relies on multiple modalities, frequently using sketches, diagrams, and graphs to support complex reasoning tasks. This is especially true in mathematics. Visual tools such as adding auxiliary lines in geometry or plotting mathematical functions are crucial for turning abstract concepts into concrete representations, making the reasoning process easier to grasp~\cite{hu2024visual}. Recently, Vision Language Models (VLMs) have achieved impressive results in mathematical domains~\cite{gao2023g,shi2024math,zhang2024mavis}. However, these models generally depend on reasoning paths that are purely text-based. This poses a significant drawback when dealing with tasks that demand visual reasoning, where a human would naturally draw a diagram or add auxiliary lines. Consequently, this lack of true multimodal reasoning often results in verbose, inefficient, or even incorrect text-based solutions for math problems (as illustrated in Figure~\ref{fig:teaser}).

Lately, research in visual understanding has introduced the concept of Visual Chain-of-Thought (Visual CoT)~\cite{shao2024visual}. These works try to achieve this by generating and modifying images directly~\cite{li2025imagine,chen2025mint,li2025zebra}. Nevertheless, this approach falls short when applied to mathematical tasks requiring high accuracy, because generating images directly cannot provide the necessary precision. Even the most advanced unified models find it difficult to perform exact mathematical operations, like drawing auxiliary lines under strict geometric rules.

Generating and editing images directly is fundamentally difficult because natural images have high-dimensional distributions, filled with intricate textures and fine details. In contrast, visual aids used in mathematics are quite different from standard image generation. For math problems, the focus is not on pixel-level features or textures. Instead, the most important factor is accurately representing structural and geometric elements, like lengths, shapes, angles, and spatial positions. This key difference indicates that the core information of mathematical diagrams is more effectively represented through structured formats rather than raw pixels. Consequently, we propose programmatic code as the ideal medium for visual reasoning in mathematics. Because code is naturally structured and text-based, it integrates perfectly with large language models~\cite{suris2023vipergpt,wang2025mathcoder,wang2023mathcoder}. This allows models to easily produce visual aids without the need for complicated distribution modeling (e.g., diffusion models).

To address this issue, we present \textbf{CodePlot-CoT-R1}, a new framework enabling Vision Language Models to conduct visual reasoning through code generation. Rather than synthesizing pixels directly, our method guides the model to write executable plotting code. The system then renders this code into images, which act as intermediate ``visual thoughts''. Finally, we feed these generated images back into the model to help it complete the reasoning process.

Realizing this idea involves solving three main challenges. First, we lack structured datasets and benchmarks for math problems that actually require visual reasoning. Most current studies only focus on understanding given figures, rather than drawing new ones to help solve a problem~\cite{lu2023mathvista,zhang2024mathverse}. To address this challenge, we construct Math-VR, a large bilingual dataset with 86.6K unique training and 2.5K unique testing problems in both English and Chinese, totaling 178K bilingual instances with visual reasoning solutions. We evaluate current top models on this benchmark to set baselines and demonstrate the difficulty of the task. Second, teaching models to use code as visual thoughts requires a bi-directional map between code and image. We handle this by building MatplotCode, an accurate image-to-code converter. We use it to build code-driven CoT data for supervised fine-tuning. Third, learning only from fixed demonstration trajectories makes the supervised model rigid and limits generalization, motivating further optimization via reinforcement learning~\cite{guo2025deepseek}. However, our trajectories interleave flexible mathematical reasoning with tightly structured plotting code. Applying GRPO~\cite{shao2024deepseekmath} with shared token supervision can penalize a correct plotting script for a subsequent calculation error. We therefore propose Decoupled Group Relative Policy Optimization, termed D-GRPO, which decouples gradient weights, KL constraints, and reward supervision between reasoning text and plotting code, evaluating reasoning on answer and step accuracy while supervising plotting code with visual figure quality feedback. Combining supervised fine-tuning with D-GRPO, CodePlot-CoT-R1 improves answer accuracy on the text-only subset by 25.8 percentage points over its base model while overcoming the rigidity of supervised fine-tuning.

\noindent The contributions of our work can be summarized as:

\begin{itemize}
    \item We propose a novel and efficient paradigm that enables VLMs to engage in visual reasoning through code generation.
    
    \item We construct \textbf{Math-VR}, the first large-scale, bilingual dataset and benchmark for mathematical problems with visual reasoning, and develop \textbf{MatplotCode}, a high-fidelity image-to-code converter for curating supervised training trajectories.
    
    \item We identify the optimization mismatch of uniform reinforcement learning on interleaved text-and-code trajectories, and propose \textbf{D-GRPO} together with task-appropriate verifiable rewards to train \textbf{CodePlot-CoT-R1}.
    
    \item Extensive experiments on Math-VR and general mathematical benchmarks validate the effectiveness and generalization of CodePlot-CoT-R1, clarify key reward design principles, and reveal clear shifts in the model's plotting and reasoning patterns.
\end{itemize}

Compared with our preliminary conference version~\cite{duan2026codeplot}, which introduced the code-driven visual reasoning paradigm, the Math-VR benchmark, MatplotCode, and a purely supervised model, this journal extension makes three major additions. First, we extend the framework from supervised fine-tuning to reinforcement learning by proposing D-GRPO and a tailored reward design to develop CodePlot-CoT-R1. Second, we present a systematic empirical study of optimization stability and reward design choices on interleaved reasoning-and-code trajectories. Third, we evaluate performance on general mathematical benchmarks and provide a detailed behavioral analysis showing how reinforcement learning overcomes the rigid plotting habits of supervised models and deepens mathematical reasoning.

\section{Related Work}
\noindent\textbf{Multimodal Math Reasoning.} Large multimodal models have shown impressive reasoning capabilities~\cite{wei2022chain,fang2025got,duan2025got}. In the mathematical domain, recent efforts generally focus on either scaling up math-specific data or designing better architectures to align vision and text. On the data side, works like G-LLaVA~\cite{gao2023g}, Math-LLaVA~\cite{shi2024math}, and MAVIS~\cite{zhang2024mavis} provide large-scale geometry and math problems, often paired with generated reasoning steps. To measure this progress, the community has introduced various benchmarks, including MathVista~\cite{lu2023mathvista}, MathVerse~\cite{zhang2024mathverse}, Math-Vision~\cite{wang2024measuring}, and MV-Math~\cite{wang2025mv}. However, a major limitation remains: most of these models only focus on understanding given images. They rarely include visual reasoning when solving problems (drawing auxiliary lines or plotting functions, etc.).

\noindent\textbf{``Thinking with Image'' Methods.} To move beyond text-only reasoning, researchers are exploring ``Thinking with image'' and Visual Chain-of-Thought, where models actively use visual aids while reasoning. A common approach is to retrieve and crop relevant parts from the input image~\cite{corbiere2025retrieval,jiang2025vlm,zhang2025cmmcot,GPT-o3,suris2023vipergpt,shao2024visual}. These cropped patches are interleaved with text to give the model better context for answering questions. Other works~\cite{li2025zebra,li2025imagine,chern2025thinking,pan2025unlocking} aim to train unified models that can auto-regressively generate both text and images. By turning images into discrete tokens or embedding features, these models can output interleaved text and visual reasoning chains, which works well for providing visual feedback in tasks like maze navigation.

\noindent\textbf{Visual Reasoning for Math Problems.} When it comes to mathematical reasoning, current visual models typically fall into two categories: interleaved ``thinking with image'' models~\cite{li2025zebra,chen2025mint,wang2025visuothink} and agents-plus-code tool use~\cite{hu2024visual,gao2023pal,zhou2023solve}. Interleaved models can directly output visual thoughts, like adding an auxiliary line. However, this generation process is hard to control, often resulting in inaccurate geometric drawings and unclear reasoning steps. On the other hand, the agent-based approach treats the model as a planner. It prompts the model to produce code snippets and call external tools (\textit{e.g.}, Python) for execution results as feedback. While this normally guarantees precise and mathematically correct outputs, the entire system heavily relies on the planner's capability. Since most planners are zero-shot and lack specific training for math tasks, they often need additional information. For instance, Visual Sketchpad~\cite{hu2024visual} can only add auxiliary lines if it is given the original matplotlib code of the input figure. This severely limits its application, especially when dealing with complex mathematical scenarios.

\noindent\textbf{Reinforcement Learning for Mathematical Reasoning.} Following DeepSeek-R1~\cite{guo2025deepseek} and OpenAI o3~\cite{GPT-o3}, Group Relative Policy Optimization (GRPO)~\cite{shao2024deepseekmath} has become a standard reinforcement learning algorithm for reasoning, with recent variants refining sampling and normalization~\cite{yu2026dapo,liu2025understanding} or differentiating tokens by entropy~\cite{wang2026beyond,wang2025stabilizing}. Applying these algorithms to mathematical trajectories has progressed along several lines: ReTool~\cite{feng2026retool} invokes Python for numerical calculation in text math; Vision-R1~\cite{huang2026vision}, MM-Eureka~\cite{meng2025mm}, and GLM-4.1V-Thinking~\cite{hong2025glm} optimize text-only chains over static images; and tool-based multimodal methods such as DeepEyes~\cite{zheng2026deepeyes} and Thyme~\cite{zhang2508thyme} crop or edit input images. However, existing methods either cannot construct precise mathematical figures from scratch, or still apply uniform GRPO updates across all tokens even when code is involved. In contrast, our D-GRPO decouples gradient weights, KL constraints, and reward supervision between mathematical reasoning and plotting code during optimization, enabling accurate figure construction, deeper reasoning, and adaptive decisions on when to plot.

\section{Math-VR: A Dataset and Benchmark for Visual Mathematical Reasoning}

Previous mathematical benchmarks like Math-500~\cite{math_500}, AIME~\cite{AIME}, and HMMT~\cite{HMMT} have tested reasoning solely in the text domain. While newer datasets such as MathVista~\cite{lu2023mathvista} and MATH-Vision~\cite{wang2024measuring} bring in multimodal elements through image-based questions, they still treat the image mainly as a static input to be parsed. In these setups, the actual reasoning process remains entirely textual. Models simply extract visual features at the beginning, without generating any intermediate visual thoughts during the problem-solving process.

We believe true visual reasoning in math goes beyond observation and understanding. It should be an active practice of ``thinking with images''. This perspective drives the design of our new benchmark, Math-VR. As highlighted in Figure~\ref{fig:teaser}(1), the core difference lies in how the problem is solved. While earlier benchmarks can be tackled with purely textual logic, Math-VR explicitly requires the generation and manipulation of multimodal reasoning content. Take the isosceles triangle example in Figure~\ref{fig:teaser}(1), which forces the solver to visualize and evaluate three distinct geometric scenarios. Instead of just reading the initial figure, models evaluated on Math-VR must actively interleave text and visual actions, such as drawing auxiliary lines, to successfully break down and solve the math problem.

\subsection{Dataset Construction}
\label{section3_2}

\begin{figure}[!t]
\centering
\begin{tcolorbox}[colframe=black, colback=white!20, arc=3mm, boxrule=0.45mm, left=2mm, right=2mm, top=1.5mm, bottom=1.5mm, width=\linewidth]
\footnotesize\setlength{\baselineskip}{10.2pt}
\begin{minipage}[c]{0.72\linewidth}
\textbf{Question:} As shown, $AB$ is a tangent to $\odot O$ at point $B$, and the extension of $AO$ meets $\odot O$ at point $C$. If $\angle A = 45^\circ$ and $AB = 2$, then $AC$ equals (\quad)?
\end{minipage}\hfill
\begin{minipage}[c]{0.25\linewidth}
\centering
\includegraphics[width=\linewidth, trim=15bp 15bp 16bp 15bp, clip]{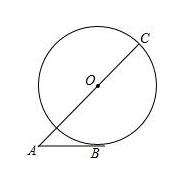}
\end{minipage}

\vspace{3pt}{\color{black!22}\hrule height 0.35pt}\vspace{3pt}

\begin{minipage}[c]{0.69\linewidth}
\textbf{Analysis:} Connect $OB$, then $\triangle AOB$ is a right triangle. Using trigonometry, we can find the length of $OA$, so $AC$ can be determined.\par\vspace{2pt}
Since $AB$ is a tangent to $\odot O$ at point $B$, thus $OB \perp AB$. In right triangle $OAB$: $OB = AB \cdot \tan A = 2 \times \tan 45^\circ = 2$; so $OA = \sqrt{OB^2 + AB^2} = \sqrt{2^2 + 2^2} = \sqrt{8} = 2\sqrt{2}$, so $AC = OA + OC = OA + OB = 2\sqrt{2} + 2$.
\end{minipage}\hfill
\begin{minipage}[c]{0.27\linewidth}
\centering
\includegraphics[width=\linewidth, trim=15bp 15bp 15bp 15bp, clip]{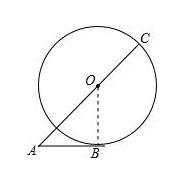}
\end{minipage}\par\vspace{2pt}
Therefore, the answer is $2\sqrt{2} + 2$.
\end{tcolorbox}
\caption{Visualization of a multimodal question sample from the Math-VR dataset.}
\label{fig:dataset_main}
\end{figure}

\begin{figure}[!t]
\centering
\begin{tcolorbox}[colframe=black, colback=white!20, arc=3mm, boxrule=0.45mm, left=2mm, right=2mm, top=1.5mm, bottom=1.5mm, width=\linewidth]
\footnotesize\setlength{\baselineskip}{9.8pt}
\textbf{Question:} Let the plane vectors $\overrightarrow{a} = (\cos\alpha, \sin\alpha)$, $\overrightarrow{b} = (\cos(\alpha+\beta), \sin(\alpha+\beta))$, $\overrightarrow{c} = (\cos(\alpha+2\beta), \sin(\alpha+2\beta))$, where $0^\circ < \beta < 180^\circ$. Then (\quad)\par\vspace{2pt}
\begin{tabular}{@{}l@{\hspace{5pt}}l@{}}
A. & $|\overrightarrow{a} - \overrightarrow{b}| = |\overrightarrow{b} - \overrightarrow{c}|$ \\[1pt]
B. & $(\overrightarrow{a} + \overrightarrow{c}) \parallel \overrightarrow{b}$ \\[1pt]
C. & If $|\overrightarrow{a} + \overrightarrow{c}| = |\overrightarrow{b}|$, then $\beta = 30^\circ$ \\[1pt]
D. & If $\overrightarrow{a} + \overrightarrow{b} + \overrightarrow{c} = \overrightarrow{0}$, then $\beta = 120^\circ$
\end{tabular}

\vspace{2.5pt}{\color{black!22}\hrule height 0.35pt}\vspace{2.5pt}

\textbf{Analysis:} Because $|\overrightarrow{a}| = |\overrightarrow{b}| = |\overrightarrow{c}| = 1$, we plot $\overrightarrow{OA} = \overrightarrow{a}$, $\overrightarrow{OB} = \overrightarrow{b}$, $\overrightarrow{OC} = \overrightarrow{c}$ respectively on the unit circle.\par\vspace{2pt}
\begin{minipage}[c]{0.64\linewidth}
\textbf{(A)} $|\overrightarrow{a} - \overrightarrow{b}| = |AB|$, $|\overrightarrow{b} - \overrightarrow{c}| = |BC|$. Since $\angle AOB = \angle BOC = \beta$, we have $|AB| = |BC|$, i.e.\ $|\overrightarrow{a} - \overrightarrow{b}| = |\overrightarrow{b} - \overrightarrow{c}|$. Therefore, \textbf{A is correct.}\par\vspace{1.5pt}
\textbf{(B)} Because $\angle AOB = \angle BOC = \beta$, $OB$ is the angle bisector of $OA$ and $OC$, and $OA = OC = 1$. By the vector addition rule, $(\overrightarrow{a} + \overrightarrow{c}) \parallel \overrightarrow{b}$. Therefore, \textbf{B is correct.}
\end{minipage}\hfill
\begin{minipage}[c]{0.33\linewidth}
\centering
\includegraphics[width=\linewidth, trim=40bp 43bp 38bp 43bp, clip]{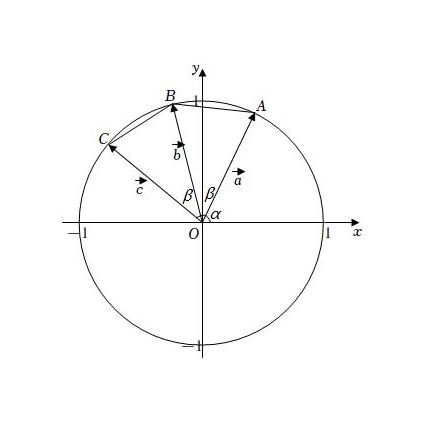}
\end{minipage}

\vspace{2pt}
\begin{minipage}[c]{0.64\linewidth}
\textbf{(C)} When $\beta = 60^\circ$, $\triangle OAB$ and $\triangle BOC$ are both equilateral triangles. By the parallelogram rule, $\overrightarrow{a} + \overrightarrow{c} = \overrightarrow{b}$, hence $|\overrightarrow{a} + \overrightarrow{c}| = |\overrightarrow{b}|$. Thus, $\beta = 60^\circ$, not $30^\circ$, so \textbf{C is incorrect.}\par\vspace{1.5pt}
\textbf{(D)} Let $(\overrightarrow{a} + \overrightarrow{c}) = \lambda\overrightarrow{b}$, $\lambda \in \mathbb{R}$. If $\overrightarrow{a} + \overrightarrow{b} + \overrightarrow{c} = \overrightarrow{0}$, then $(\lambda + 1)\overrightarrow{b} = \overrightarrow{0}$, giving $\lambda = -1$. By the vector rule, $\triangle ABC$ is equilateral, so $\beta = 120^\circ$. Hence, \textbf{D is correct.}
\end{minipage}\hfill
\begin{minipage}[c]{0.33\linewidth}
\centering
\includegraphics[width=\linewidth, trim=44bp 49bp 45bp 48bp, clip]{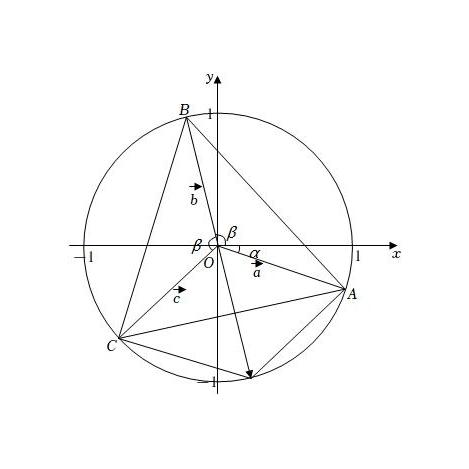}
\end{minipage}\par\vspace{2pt}
\textbf{Therefore, the correct options are: A, B, D.}
\end{tcolorbox}
\caption{Visualization of a text-only question sample from the Math-VR dataset.}
\label{fig:dataset_text}
\end{figure}

\noindent\textbf{Data Collection and Filtering Pipeline.} Our construction process begins by gathering 900,000 middle-school and high-school level math problems from open online sources. A strict prerequisite is that every solution must contain at least one visual figure within its step-by-step analysis. To ensure the visual elements are genuinely useful, we deploy Qwen-2.5-VL-72B to filter any images that are irrelevant or contain only text, only including geometric or mathematical diagrams that are indispensable for the proof. We also leverage GPT-4.1 as a final rigorous filter to eliminate logically broken or incomplete problems. The result of this pipeline is the \textbf{Math-VR dataset}. Containing 178,150 high-quality bilingual (English and Chinese) questions, it stands as the first large-scale corpus explicitly designed for multimodal mathematical reasoning. Specifically, raw images embedded in web-scraped solutions fall into three categories: scanned text snippets, genuine mathematical diagrams (\textit{e.g.}, geometric constructions and function curves), and decorative icons. After Qwen-2.5-VL-72B retains entries containing authentic mathematical diagrams, we employ GPT-4.1 to transcribe remaining text-only scans and reorganize each raw record into decoupled, standardized Markdown documents for the problem statement and step-by-step derivation, stripping post-answer remarks and discarding entries whose figures appear only after the final conclusion. Following automated coherence verification, all curated problems are translated to yield 89,075 unique problems, corresponding to 178,150 bilingual pairs split into 86,575 training and 2,500 evaluation problems per language.

\noindent\textbf{Dataset Composition and Statistics.} Every filtered question in the Math-VR dataset is structured into a triplet: the problem, the detailed analysis, and the final answer. The dataset spans a broad spectrum of mathematical disciplines, covering Algebra, Calculus, and Statistics, though Geometry constitutes the vast majority (81\%). In terms of input formats, 71\% of the questions are multimodal, while the remaining 29\% are purely text-based. The dataset is categorized into subdomains and knowledge points (\textit{e.g.}, Triangles, Circles, Quadrilaterals, Area, and Perimeter). To build this hierarchical taxonomy, we first sample several thousand problem-solution pairs and prompt GPT-4.1 to annotate each item with a root discipline, a subdomain, and a primary mathematical concept, which are then consolidated with formal mathematical definitions into a three-tier knowledge tree covering all 89,075 unique problems. Within the dominant Geometry domain (81\%), problems span Plane Geometry, Solid Geometry, and Analytic Geometry across fine-grained concepts such as triangles, circles, quadrilaterals, and metric calculations. Table~\ref{tab:statistics_dataset} summarizes the structural profile of the full dataset: single-part and multi-part problems are nearly balanced at 51\% and 49\%, and open-ended answer-based questions form the majority across both splits.

\begin{table}[t]
\centering
\caption{\textbf{Key Statistics for Math-VR Dataset.} We report statistics of our dataset, including problem counts, modalities, question formats, token lengths, and image statistics.}
\label{tab:statistics_dataset}
\footnotesize
\renewcommand{\arraystretch}{1.15}
\begin{tabular*}{0.86\linewidth}{@{\extracolsep{\fill}}lc@{}}
    \toprule
    \textbf{Statistics} & \textbf{Number} \\
    \midrule
    \textbf{Total Unique Problems} & \textbf{89,075} \\
     \ - Training / Testing & 86,575 / 2,500 \\
     \ - Text / Multimodal & 29\% / 71\% \\
    \midrule
    \textbf{Single-Part Problems} & \textbf{51\%} \\
     \ - Answer-based & 55\% \\
     \ - Multiple-choice & 40\% \\
     \ - Proof-based & 5\% \\
    \midrule
    \textbf{Multi-Part Problems} & \textbf{49\%} \\
     \ - Answer-based & 72\% \\
     \ - Proof-based & 25\% \\
     \ - Multiple-choice & 3\% \\
     \ - 2 / 3 / 4 / 5+ sub-questions & 51\% / 40\% / 7\% / 2\% \\
    \midrule
    \textbf{Average Length (text tokens)} & \\
     \ - Question & 131.64 \\
     \ - Solution & 510.76 \\
    \midrule
    \textbf{Multimodal Question Image} & \\
     \ - Average number & 1.05 \\
     \ - Average resolution & $208 \times 139$ \\
    \midrule
    \textbf{Solution Image} & \\
     \ - Average number & 1.15 \\
     \ - Average resolution & $199 \times 151$ \\
    \bottomrule
\end{tabular*}
\end{table}

\noindent\textbf{Visualization Examples of Math-VR.} Figures~\ref{fig:dataset_main} and~\ref{fig:dataset_text} present representative multimodal and text-only samples from our dataset, respectively. Every solution in Math-VR combines logical and visual reasoning steps. The images in the analysis directly illustrate important geometric relationships and intermediate steps, whether adding auxiliary radii onto an input circle diagram (Figure~\ref{fig:dataset_main}) or plotting unit-circle vector configurations from a purely textual problem (Figure~\ref{fig:dataset_text}). This makes the problem-solving process much easier to follow, showing exactly how visual aids support and enhance the text.

\subsection{Benchmark and Evaluation}
\label{section3_3}

\noindent\textbf{Construction of Math-VR Benchmark.} To systematically assess the multimodal mathematical reasoning capabilities of various models, we establish the Math-VR benchmark from the Math-VR dataset through a rigorous curation pipeline. Initially, we discard proof-oriented problems, given the inherent subjectivity and complexity involved in verifying their logical correctness. Furthermore, the majority of multiple-choice formats are filtered out to mitigate the impact of random guessing on performance metrics. Subsequently, we sample 3,000 unique candidate problems for comprehensive human verification, deliberately filtering out flawed items or problems where the visual reasoning requirement is marginal, which yields 2,500 unique verified problems corresponding to 5,000 bilingual benchmark instances across English and Chinese.




\begin{table}[!t]
\centering
\caption{\textbf{Key Statistics for Math-VR Benchmark.} We report statistics of our benchmark, including token lengths of questions and solutions, as well as the number and resolution of images.}
 \label{tab:statistics_benchmark}
\footnotesize
\renewcommand{\arraystretch}{1.15}
\begin{tabular*}{0.86\linewidth}{@{\extracolsep{\fill}}lc@{}}
    \toprule
    \textbf{Statistics} & \textbf{Number} \\
    \midrule
    \textbf{Question Length (text tokens)} & \\
     \ - Minimum & 9 \\
     \ - Maximum & 602 \\
     \ - Average & 144.23 \\
    \midrule
    \textbf{Solution Length (text tokens)} & \\
     \ - Minimum & 46 \\
     \ - Maximum & 2753 \\
     \ - Average & 591.14 \\
    \midrule
    \textbf{\# Images in Each Question} & \\
     \ - Maximum number & 4 \\
     \ - Average number & 1.04 \\
     \ - Average resolution & $320 \times 320$ \\
    \midrule
    \textbf{\# Images in Each Solution} & \\
     \ - Maximum number & 7 \\
     \ - Average number & 1.24 \\
     \ - Average resolution & $305 \times 305$ \\
    \bottomrule
\end{tabular*}
\end{table}

 \begin{figure}[!t]
 \centering
\includegraphics[width=\linewidth]
{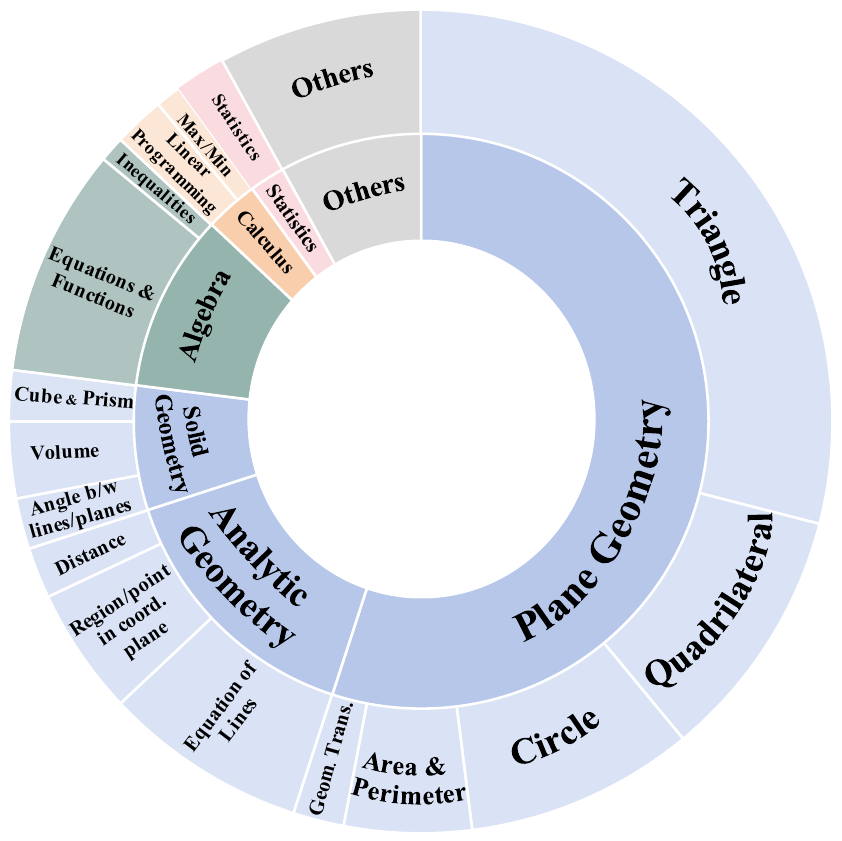}
 \caption{\textbf{Distribution of Knowledge Types in Math-VR Benchmark.} Geometry constitutes the majority of problems (77\%), with Algebra and Calculus comprising 13\%. } 
 \label{fig:benchmark_category}

\end{figure}

\noindent\textbf{Benchmark Composition and Distribution.} The Math-VR benchmark is divided into two subsets: the Text subset contains 1,000 text-only problems and the Multimodal subset comprises 1,500 problems paired with mathematical diagrams. Crucially, regardless of the initial input modality, successfully solving any problem within this benchmark necessitates active visual imagination and reasoning. A comprehensive quantitative breakdown, alongside the distribution of mathematical knowledge categories, is detailed in Table~\ref{tab:statistics_benchmark} and Figure~\ref{fig:benchmark_category}.

\begin{figure*}[!t]
    \centering
    \includegraphics[width=\linewidth]{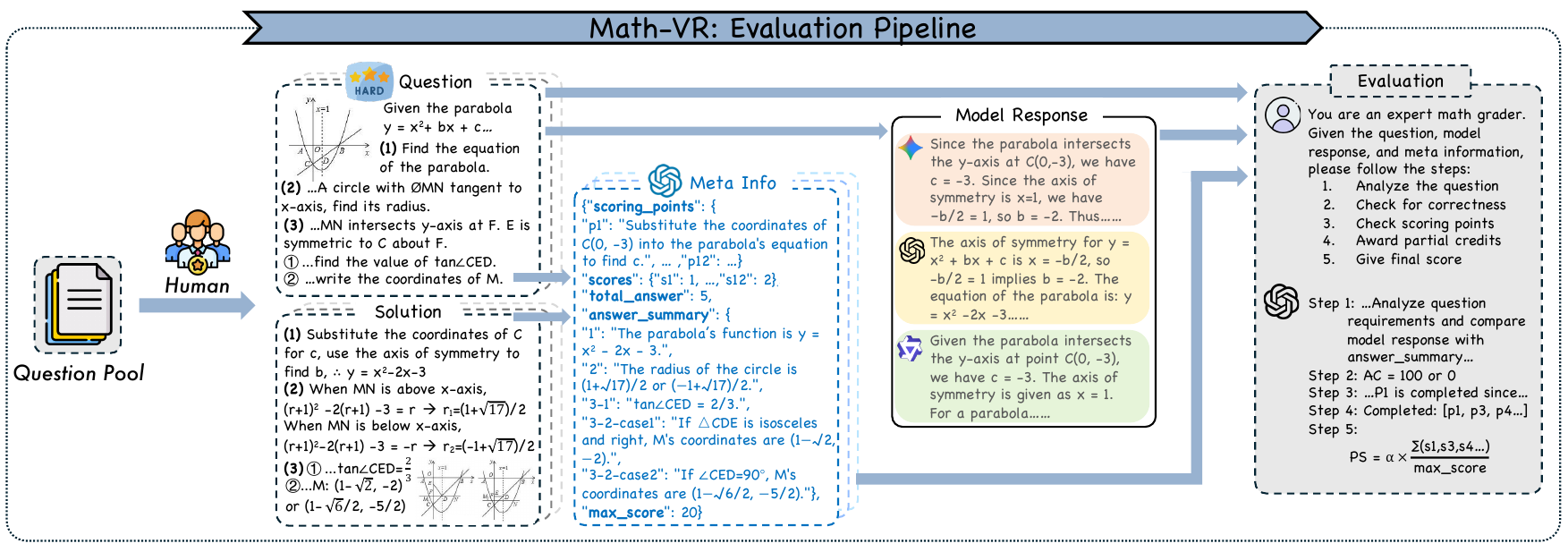}
    \caption{\textbf{The Math-VR Automated Evaluation Pipeline.} This diagram outlines our VLM-driven grading pipeline designed to benchmark multimodal mathematical reasoning capabilities. Model performance is evaluated through two metrics: Answer Correctness (AC), which serves as a strict binary judgment of the final answer, and Process Score (PS), which provides a fine-grained assessment on intermediate problem-solving steps.}
    \label{fig:benchmark}
\end{figure*}

\noindent\textbf{Evaluation Metrics.} Figure~\ref{fig:benchmark} outlines the automated grading framework for Math-VR, which relies on GPT-4.1~\cite{GPT-4.1} as the primary evaluator. To thoroughly assess model capabilities, we establish two criteria: Answer Correctness (AC) and Process Score (PS).

Because our dataset contains highly varied, open-ended outputs ranging from numerical intervals to brief text, we initially instruct the VLM to parse the analysis and extract a concise, standardized final answer. Concurrently, the evaluator is tasked with breaking down the reference solution into ``scoring points.'' These points represent critical milestones in the problem-solving trajectory, such as theorem applications, logical deductions, and performing calculations. Each milestone is assigned a weight (typically 1 or 2) proportional to its difficulty. These standardized answers and weighted steps then serve as the ground-truth baseline for scoring model predictions.

\noindent \textbf{(1) Answer Correctness (AC):} Designed to guarantee an objective and reproducible assessment, AC operates as a strict binary check against the ground truth. A model response scores 100 only if it perfectly matches the extracted final answer; any deviation or missing element yields a score of 0.

\noindent \textbf{(2) Process Score (PS):} Recognizing that a flawed final answer might still stem from a partially valid reasoning chain, this metric provides granular credit. It rewards models for successfully reaching intermediate milestones. Naturally, if a model achieves perfect Answer Correctness (AC=100), it automatically earns a PS of 100. Given the advanced difficulty of the problems, arriving at the exact correct answer through pure chance is virtually impossible. For responses with incorrect final answers, the Process Score for a given question $q$ is calculated as follows:
\begin{equation}
    \text{PS}(q) = \alpha \times \frac{\sum_{j=1}^{m} v_j}{\sum_{i=1}^{n} v_i} \times 100
\label{equ2}
\end{equation}
where $n$ denotes the total number of available scoring points, and $m$ represents the count of points successfully satisfied by the model. The variable $v_j$ indicates the assigned weight of the $j$-th achieved point, and $v_i$ is the weight of the $i$-th total point. The coefficient $\alpha = 0.7$ acts as a penalty factor applied when the ultimate conclusion is wrong.

To validate the reliability of this automated extraction, human experts manually audited the VLM-generated summaries and scoring points across the benchmark. Specifically, 15 senior STEM undergraduates manually review the candidate benchmark items to discard flawed or overly elementary questions that do not require non-trivial visual reasoning, while calibrating the extracted ground-truth answers and verifying the reasonableness and weight consistency of every scoring milestone, achieving over 96\% human-VLM agreement.

\begin{figure*}[t]
    \centering
    \includegraphics[width=\linewidth,trim=0 13bp 0 10bp,clip]{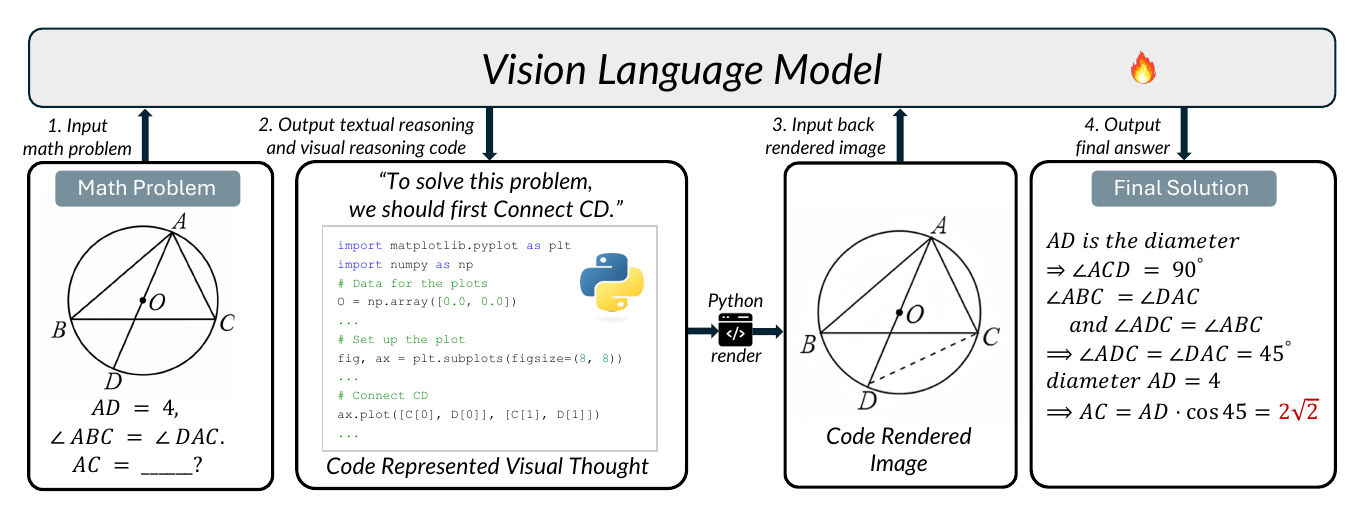}
    \caption{\textbf{Overview of the CodePlot-CoT paradigm for mathematical visual reasoning.} Our framework interleaves natural language reasoning with code-driven visual reasoning. Whenever a problem-solving step requires visual aid, the model outputs executable Python code. These codes are externally rendered into precise diagrams and immediately input back into the model. This closed-loop process enables the system to condition its subsequent logical steps on verifiable, self-generated visual aids, significantly improving the accuracy of the final answer. Notably, the paradigm supports multi-step reasoning with interleaved text and multi-image sequences.}
    \label{fig:main_figure}
\end{figure*}

\section{CodePlot-CoT Paradigm and Supervised Fine-Tuning}

\subsection{Overview of CodePlot-CoT Paradigm}
Conventional Vision-Language Models encounter significant bottlenecks when mathematical problem-solving demands visual aids. The predominant reliance on purely textual chain-of-thought often falls short in capturing intricate geometric relationships. While recent explorations into Visual CoT attempt to bridge this gap by directly generating or manipulating images, standard pixel-level generation models struggle to satisfy the strict spatial and geometric constraints required in mathematics. Consequently, these limitations prevent models from accurate visual reasoning in mathematics.

To overcome these limitations, we introduce CodePlot-CoT. Our paradigm reconsiders ``visual thoughts'' not as pixel-based images, but as executable plotting code. The fundamental intuition here is to translate a difficult image-generation problem into a structured language modeling task, thereby leveraging the model's inherent proficiency in coding. Unlike natural photographs, mathematical diagrams do not require photorealistic textures or high-fidelity pixel distributions. Their utility lies entirely in structural accuracy: exact shapes, absolute coordinates, and precise angular properties. Executable code is uniquely suited to explicitly define these mathematical parameters. By completely bypassing the complex distribution modeling of pixel space, our approach allows the model to dedicate its focus strictly to geometric and structural logic.

The CodePlot-CoT paradigm is illustrated in Figure~\ref{fig:main_figure}. Our paradigm interleaves textual reasoning with code-driven visual reasoning. Initially, the model generates a natural language reasoning chain. The moment a visual aid is required (\textit{e.g.}, constructing an auxiliary line), the model outputs a script of executable plotting code. An external interpreter executes this code, rendering a mathematical figure that is immediately re-input into the model. This closed-loop mechanism equips the paradigm with perfectly precise, self-generated visual evidence. Ultimately, our paradigm shifts the model from a textual-only thinking process to a multimodal reasoning chain that can propose, visualize, and verify mathematical reasoning steps in real time.

\subsection{Curating Code-Driven CoT Data via Image-to-Code Converter}

Training the CodePlot-CoT model strictly depends on high-quality datasets that seamlessly combine visual figures, executable plotting code, and logical reasoning steps, as depicted in Figure~\ref{fig:main_figure}. This paired data is essential for teaching the model to translate visual thoughts into precise programming codes. However, current mathematical datasets rarely include the corresponding code annotations of intermediate visual reasoning images. This absence makes it challenging to gather the data necessary to train a code-driven CoT model. Consequently, there is a critical need for a robust mechanism to convert mathematical diagrams into plotting code. Unfortunately, open-source converters tailored for fine-grained mathematical geometry remain unavailable. Even closed-source large multimodal models (\textit{e.g.}, Gemini-2.5-Pro, GPT-5) struggle to perform reliable zero-shot image-to-code translations for complex math diagrams, making them impractical for large-scale data curation. To resolve this data scarcity, we introduce \textbf{MatplotCode}, a specialized converter designed to accurately parse mathematical figures into plotting code. MatplotCode facilitates the mass production of code-image pairs, laying the groundwork for assembling our CodePlot-CoT fine-tuning dataset.

We adopt the ImgCode-8.6M dataset from MathCoder-VL~\cite{wang2025mathcoder} as the core foundation for our training pipeline. We first filter out non-standard mathematical images containing distorted layouts or chaotic visual noise, retaining a high-quality subset that strictly focuses on well-defined geometric figures and function graphs. Notably, all corresponding scripts are written in Python. We train MatplotCode exclusively on this refined subset, resulting in a model that achieves exceptional generalization and high-fidelity code reconstruction. To guarantee the highest quality for our supervised fine-tuning data, we apply MatplotCode to generate several candidate Python codes for each input diagram. We then utilize GPT-4.1 as an automated judge to identify and select the most accurate code representation.

\subsection{Supervised Fine-Tuning}
\label{section_4_3}
Training CodePlot-CoT-R1 follows a two-stage pipeline where Stage I performs supervised fine-tuning and Stage II performs reinforcement learning. In Stage I, our supervised training leverages a two-step strategy based on the Qwen-2.5-VL-32B model. Specifically, both MatplotCode and CodePlot-CoT adopt Qwen-2.5-VL-32B-Instruct as the base backbone. During training, input problem diagrams are padded to squares and randomly resized with side lengths in $[224, 560]$ to encourage scale robustness, whereas self-rendered intermediate plots in the reasoning loop are square-padded at a fixed $448 \times 448$ resolution to preserve fine-grained labels and auxiliary lines.

In the first step, the model is trained to extract code-relevant visual features and master code generation through Image-to-Code training. This step begins with a modality alignment phase where only the ViT and projector are updated for 1 epoch, followed by 2 epochs of full-parameter fine-tuning using a learning rate of 2e-5 and a batch size of 512.

The second step then performs supervised fine-tuning on Math-VR for 5,000 steps with a learning rate of 3e-5 and a batch size of 256, enabling the model to effectively interleave code generation within its reasoning process. Rather than re-initializing from the raw base VLM, this second step starts directly from the vision-aligned MatplotCode checkpoint obtained in the first step; both training phases are executed on 64 NVIDIA H800 GPUs, requiring roughly 36 hours per phase. Notably, loss is exclusively computed on the textual reasoning chains and generated code, while no loss is applied to the rendered images in the sequence.

Supervised fine-tuning yields CodePlot-CoT, which reliably generates executable plotting scripts and follows the closed-loop reasoning format. However, supervised fine-tuning alone imitates fixed demonstration trajectories and introduces two clear limitations. First, because almost every training sample includes a plotted figure, the model develops a rigid habit of plotting on nearly all inputs, even on problems where drawing is unnecessary. Second, static imitation restricts the model from exploring alternative reasoning paths and limits generalization beyond the training distribution. Motivated by these limitations, we introduce Stage II reinforcement learning in the next section to teach the model both when to plot and how to reason more deeply.

\begin{figure*}[t]
    \centering
    \setlength{\unitlength}{\dimexpr\linewidth/1000\relax}
    \begin{picture}(1000,400)
        \put(0,0){\includegraphics[width=\linewidth]{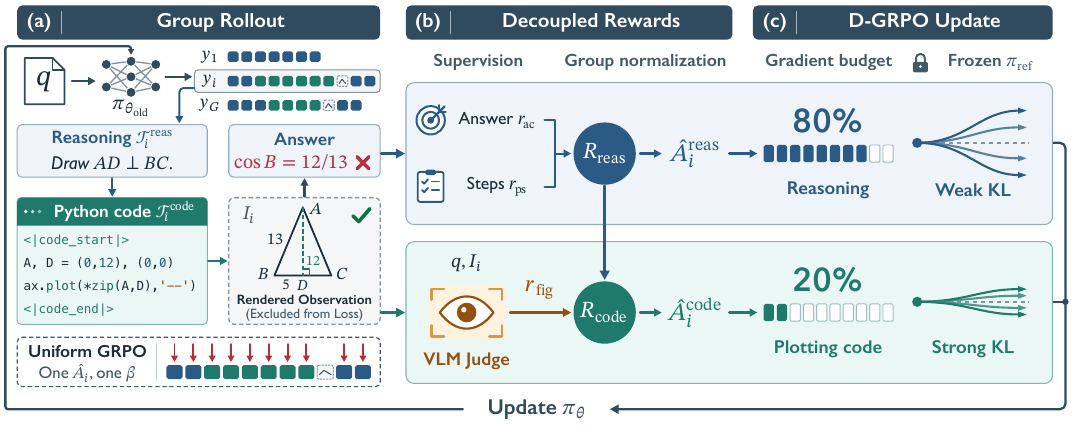}}
        \put(771.5,341.5){\makebox(0,0){\colorbox{white}{\resizebox{0.14\linewidth}{!}{\sffamily\bfseries\textcolor[HTML]{425969}{Target weighting budget}}}}}
    \end{picture}
    \caption{\textbf{Overview of D-GRPO training for CodePlot-CoT-R1.} (a) Given a problem $q$, the policy samples a group of closed-loop trajectories interleaving reasoning $\mathcal{T}_i^{\mathrm{reas}}$, plotting code $\mathcal{T}_i^{\mathrm{code}}$, and rendered observations $I_i$. (b) Reasoning and code receive decoupled rewards and group advantages, with a VLM judge supervising figure quality. (c) The target weighting budget is 80\% for reasoning and 20\% for code before capping. Code receives a stronger KL penalty.}
    \label{fig:dgrpo_framework}
\end{figure*}

\section{CodePlot-CoT-R1: Reinforcement Learning via D-GRPO}
\label{sec:method_rl}

While supervised fine-tuning enables CodePlot-CoT to generate executable plotting code reliably, static imitation leaves the model overly rigid in its plotting habits and limits exploration on complex or unseen problems. In Stage II of our training pipeline, as illustrated in Figure~\ref{fig:dgrpo_framework}, we optimize CodePlot-CoT using Decoupled Group Relative Policy Optimization (D-GRPO) to unlock autonomous exploration and adaptive visual tool use, yielding \textbf{CodePlot-CoT-R1}.

\subsection{GRPO Baseline and Its Optimization Mismatch}
\label{sec:rl_motivation}

Given a mathematical problem $q$, we follow Group Relative Policy Optimization (GRPO)~\cite{shao2024deepseekmath} and sample a group of $G$ candidate trajectories $\{y_i\}_{i=1}^G \sim \pi_{\theta_{\mathrm{old}}}(\cdot \mid q)$. We normalize their scalar rewards $\{R_i\}_{i=1}^G$ within the group to obtain one advantage $\hat{A}_i$ per trajectory.

The original GRPO objective first averages token losses within each trajectory and then averages across trajectories. Following DAPO~\cite{yu2026dapo}, we instead normalize by the total number of model-generated tokens in the group and use asymmetric clipping. Unlike DAPO, we retain an explicit KL penalty against the frozen supervised reference policy. Our GRPO baseline maximizes:
\begin{equation}
\begin{aligned}
\mathcal{J}_{\mathrm{GRPO}}(\theta) &= \mathbb{E}_{q,\,\{y_i\}}\Bigg[ \frac{1}{N_{\mathcal{T}}} \sum_{i=1}^G \sum_{t \in \mathcal{T}_i} \Big( \mathcal{L}_{i,t}^{\mathrm{clip}}(\theta;\, \hat{A}_i) \\
&\quad - \beta\,\mathbb{D}_{\mathrm{KL},i,t}(\pi_\theta \,\|\, \pi_{\mathrm{ref}}) \Big) \Bigg],
\end{aligned}
\label{eq:grpo}
\end{equation}
where $\mathcal{T}_i$ denotes the set of model-generated tokens in $y_i$, $N_{\mathcal{T}} = \sum_{i=1}^G |\mathcal{T}_i|$, and $c_{i,t} = (q, y_{i,<t}, \mathcal{I}_{i,<t})$ denotes the multimodal context at step $t$ including any previously rendered figures $\mathcal{I}_{i,<t}$. The importance ratio at token $t$ is
\[
\rho_{i,t}(\theta) = \frac{\pi_\theta(y_{i,t} \mid c_{i,t})}{\pi_{\theta_{\mathrm{old}}}(y_{i,t} \mid c_{i,t})}.
\]
Writing $\rho = \rho_{i,t}(\theta)$ for brevity, the clipped objective is
\[
\begin{aligned}
\mathcal{L}_{i,t}^{\mathrm{clip}}(\theta;\,\hat{A}_i)
&= \min\big(\rho\hat{A}_i,\,\mathrm{clip}(\rho,1-\varepsilon_{\mathrm{low}},1+\varepsilon_{\mathrm{high}})\hat{A}_i\big).
\end{aligned}
\]
The KL term compares the policy with the supervised reference policy at the same multimodal context:
\[
\mathbb{D}_{\mathrm{KL},i,t}(\pi_\theta\,\|\,\pi_{\mathrm{ref}})
= \mathbb{D}_{\mathrm{KL}}\!\big(\pi_\theta(\cdot \mid c_{i,t})\,\|\,\pi_{\mathrm{ref}}(\cdot \mid c_{i,t})\big).
\]

In our closed-loop paradigm, the model alternates between writing natural language mathematical reasoning and executable Python plotting scripts enclosed by \texttt{<|code\_start|>} and \texttt{<|code\_end|>}. Externally rendered figures are inserted into the context as observations and excluded from $\mathcal{T}_i$, so the generated tokens $\mathcal{T}_i$ split cleanly into reasoning tokens $\mathcal{T}_i^{\mathrm{reas}}$ and plotting code tokens $\mathcal{T}_i^{\mathrm{code}}$.

We refer to the baseline in Eq.~(\ref{eq:grpo}) as \emph{Uniform GRPO}. Here, ``uniform'' means that reasoning and plotting code tokens within each trajectory share the same advantage $\hat{A}_i$ and a single global KL coefficient $\beta$, without component-specific reweighting. Both Uniform GRPO and D-GRPO use the same token-level loss normalization and clipping bounds.

For CodePlot-CoT, treating reasoning and plotting code uniformly poses three challenges. First, mathematical reasoning tokens explore diverse solution branches and have much higher predictive entropy than Python plotting scripts, which follow fixed library functions and strict formatting rules. Second, defining coordinates, figure layouts, and annotations in Matplotlib requires many tokens, causing $\mathcal{T}_i^{\mathrm{code}}$ to take up the majority of generated tokens while $\mathcal{T}_i^{\mathrm{reas}}$ accounts for a much smaller share. Third, evaluating an entire trajectory with a single scalar reward conflates mathematical deduction with diagram quality: a final calculation slip penalizes valid plotting scripts, whereas guessing the right answer reinforces inaccurate diagrams, and broadcasting a figure reward across all tokens encourages the model to substitute drawing for mathematical reasoning.

Under token-level loss normalization, lengthy plotting scripts account for a disproportionate fraction of the loss terms, potentially dominating policy updates despite their relatively rigid structure. Over extended training, a small global $\beta$ fails to keep the generated code executable and leads to rising execution errors, whereas a large global $\beta$ restricts mathematical reasoning exploration.
\vspace{-10pt}
\subsection{Decoupled Group Relative Policy Optimization (D-GRPO)}
\label{sec:dgrpo}

D-GRPO extends Eq.~(\ref{eq:grpo}) with separate token weights, KL penalties, and advantages for reasoning and plotting code (Figure~\ref{fig:dgrpo_framework}(b)--(c)).

Specifically, let $f_i^{\mathrm{reas}} = |\mathcal{T}_i^{\mathrm{reas}}| / |\mathcal{T}_i|$ and $f_i^{\mathrm{code}} = |\mathcal{T}_i^{\mathrm{code}}| / |\mathcal{T}_i|$ denote the token proportions of reasoning and code in trajectory $y_i$, and let $\hat{A}_i^{\mathrm{reas}}$ and $\hat{A}_i^{\mathrm{code}}$ denote their respective group-normalized advantages. For mixed trajectories, the target weighting budget is $w_{\mathrm{reas}}$ for reasoning and $1-w_{\mathrm{reas}}$ for code. We define the token-level advantage as:
\begin{equation}
\tilde{A}_{i,t} = \begin{cases}
\min\!\left(w_{\max},\; \dfrac{w_{\mathrm{reas}}}{f_i^{\mathrm{reas}}}\right) \hat{A}_i^{\mathrm{reas}}, & t \in \mathcal{T}_i^{\mathrm{reas}}, \\[8pt]
\min\!\left(w_{\max},\; \dfrac{1 - w_{\mathrm{reas}}}{f_i^{\mathrm{code}}}\right) \hat{A}_i^{\mathrm{code}}, & t \in \mathcal{T}_i^{\mathrm{code}},
\end{cases}
\label{eq:dgrpo_params}
\end{equation}
where $w_{\max}$ caps the per-token multipliers. For pure-text trajectories ($f_i^{\mathrm{code}}=0$), we set $\tilde{A}_{i,t}=\hat{A}_i^{\mathrm{reas}}$. We assign KL weights $\beta(t) = \beta_{\mathrm{reas}}$ for $t \in \mathcal{T}_i^{\mathrm{reas}}$ and $\beta(t) = \beta_{\mathrm{code}}$ for $t \in \mathcal{T}_i^{\mathrm{code}}$, with $\beta_{\mathrm{code}} \gg \beta_{\mathrm{reas}}$. The weaker penalty encourages exploration in reasoning, while the stronger penalty keeps plotting code close to $\pi_{\mathrm{ref}}$. Substituting $\tilde{A}_{i,t}$ and $\beta(t)$ into Eq.~(\ref{eq:grpo}) gives the D-GRPO objective:
\begin{equation}
\begin{aligned}
\mathcal{J}_{\mathrm{D\text{-}GRPO}}(\theta) &= \mathbb{E}_{q,\,\{y_i\}}\Bigg[ \frac{1}{N_{\mathcal{T}}} \sum_{i=1}^G \sum_{t \in \mathcal{T}_i} \Big( \mathcal{L}_{i,t}^{\mathrm{clip}}(\theta;\, \tilde{A}_{i,t}) \\
&\quad - \beta(t)\,\mathbb{D}_{\mathrm{KL},i,t}(\pi_\theta \,\|\, \pi_{\mathrm{ref}}) \Big) \Bigg].
\end{aligned}
\label{eq:dgrpo_obj}
\end{equation}

\subsection{Decoupled Reward Design}
\label{sec:rl_reward}

To align supervision with the distinct roles of $\mathcal{T}_i^{\mathrm{reas}}$ and $\mathcal{T}_i^{\mathrm{code}}$, we compute separate rewards for mathematical reasoning and visual plotting, paired with variance-floored group normalization.

Many problems in Math-VR contain multiple sub-questions where binary final-answer checking yields all-zero rewards early in RL. For reasoning tokens $\mathcal{T}_i^{\mathrm{reas}}$, we therefore combine binary Answer Correctness $r_{\mathrm{ac}}$ and normalized rubric Process Score $r_{\mathrm{ps}}$:
\begin{equation}
R_{\mathrm{reas}}(q, y_i) = \alpha_{\mathrm{ac}}\, r_{\mathrm{ac}}(q, y_i) + (1 - \alpha_{\mathrm{ac}})\, r_{\mathrm{ps}}(q, y_i),
\label{eq:math_reward}
\end{equation}
where $\alpha_{\mathrm{ac}}$ places primary weight on complete answer correctness while keeping a smaller weight on partial step credit to provide progress signals on multi-part problems; for single-part problems without step rubrics, $r_{\mathrm{ps}}$ reduces to $r_{\mathrm{ac}}$. Because $\mathcal{T}_i^{\mathrm{reas}}$ receives no artificial bonus for invoking code, drawing unnecessary figures brings no extra reward to reasoning tokens. On elementary or already-illustrated problems where direct derivation suffices, non-plotting trajectories achieve full $R_{\mathrm{reas}}$ without extra code length, allowing the model to naturally learn when plotting is needed.

For trajectories that invoke plotting and produce rendered figures $\mathcal{I}_i = \{I_{i,m}\}_{m=1}^{M_i}$, relying solely on final-answer correctness leaves diagram quality unsupervised: valid geometric constructions may be penalized when a subsequent calculation slips, while distorted or incomplete plots may be reinforced if the final answer is guessed correctly. Conversely, adding a figure reward globally across all tokens diverts optimization away from text deduction. We therefore evaluate each rendered figure $I_{i,m}$ using the Qwen-2.5-VL-32B model as the vision-language judge against the problem statement $q$ along three binary criteria in $\{0, 1\}$: mathematical consistency with stated conditions ($g_{i,m}^{\mathrm{cons}}$), figure completeness without boundary clipping ($g_{i,m}^{\mathrm{comp}}$), and label readability without severe overlap ($g_{i,m}^{\mathrm{read}}$). If a plotting script fails to execute, the rollout terminates immediately. The failed attempt earns no figure-quality credit. A blank image receives a figure score of zero; each nonblank figure receives $r_{\mathrm{fig}}(q, I_{i,m}) = \frac{1}{3}\big(g_{i,m}^{\mathrm{cons}} + g_{i,m}^{\mathrm{comp}} + g_{i,m}^{\mathrm{read}}\big) \in [0, 1]$. For $M_i \geq 1$, we average the scores of the rendered figures in $y_i$ as $\bar{r}_{\mathrm{fig}}(q, \mathcal{I}_i) = \frac{1}{M_i}\sum_{m=1}^{M_i} r_{\mathrm{fig}}(q, I_{i,m})$. We then define the code-component reward by combining mathematical outcome and visual quality:
\begin{equation}
R_{\mathrm{code}}(q, y_i) = (1 - \alpha_{\mathrm{fig}})\, R_{\mathrm{reas}}(q, y_i) + \alpha_{\mathrm{fig}}\, \bar{r}_{\mathrm{fig}}(q, \mathcal{I}_i),
\label{eq:code_reward}
\end{equation}
where $\alpha_{\mathrm{fig}}$ balances end-task utility and diagram fidelity. Routing $\bar{r}_{\mathrm{fig}}$ exclusively to $\mathcal{T}_i^{\mathrm{code}}$ directly improves diagram accuracy without interfering with mathematical reasoning tokens.

Finally, when all $G$ rollouts on a hard multi-part problem fail to reach full correctness, small differences in partial credit produce a tiny group standard deviation $\sigma_g^c$, which overly magnifies minor scoring noise under standard normalization. For each component $c \in \{\mathrm{reas}, \mathrm{code}\}$, we introduce a standard-deviation floor $\sigma_{\min}$:
\begin{equation}
\hat{A}_i^c = \frac{R_c(q, y_i) - \mu_g^c}{\max(\sigma_g^c,\; \sigma_{\min})},
\label{eq:std_floor}
\end{equation}
where $\mu_g^c$ and $\sigma_g^c$ are the group mean and standard deviation of $R_c$, computed over plotting rollouts in the group for $c = \mathrm{code}$. This leaves normal mixed-outcome groups unchanged while preventing extreme scaling in low-variance groups.

\section{Experiments}
\subsection{RL Training Setup}
\label{sec:rl_setup}

To avoid zero-gradient saturation on problems already memorized during SFT~\cite{yu2026dapo}, we construct an RL training pool of 12,035 unique problems balanced at 40\% text-only and 60\% multimodal instances, strictly deduplicated against all evaluation benchmarks. Specifically, 45\% of the pool consists of hard Math-VR problems retained after excluding items solved across all four stochastic passes by CodePlot-CoT. We obtain some of these hard examples by splitting multi-part Math-VR problems into single-part training instances. The remaining 55\% of the pool consists of unseen visual and mathematical problems drawn from DeepVision~\cite{sun2026deepvision} and NuminaMath~\cite{li2024numinamath}. Initializing from CodePlot-CoT, we perform full-parameter reinforcement learning for 1,000 steps with a prompt batch size of 32, using a peak learning rate of 2e-6 with 50 linear warmup steps and a cosine decay schedule. During training, we sample $G=8$ trajectories per problem at a rollout temperature of 1.2 with a maximum response length of 6,144 tokens and at most 2 rendered figure observations, set clipping ratios $\varepsilon_{\mathrm{low}} = 0.20$ and $\varepsilon_{\mathrm{high}} = 0.28$, and use the Qwen-2.5-VL-32B model as the online reward judge to evaluate mathematical responses, step rubrics, and rendered figure quality. We use an 80/20 target weighting budget ($w_{\mathrm{reas}}=0.8$, $w_{\max}=3.0$), decoupled KL coefficients $\beta_{\mathrm{code}} = 0.03$ and $\beta_{\mathrm{reas}} = 0.0002$, reasoning reward weight $\alpha_{\mathrm{ac}} = 0.8$, figure quality weight $\alpha_{\mathrm{fig}} = 0.3$, and variance floor $\sigma_{\min} = 0.25$. At evaluation time, all models use greedy decoding.

Instead of relying on larger or proprietary models, we use the Qwen-2.5-VL-32B model as an online reward judge. Because verifying a solution against reference answers and inspecting a rendered plot against stated conditions is substantially easier than solving the problem from scratch, Qwen-2.5-VL-32B serves as an accurate verifier. To validate its reliability, we sample 200 model-generated trajectories in a balanced stratified manner, comprising 100 text-only and 100 multimodal problems, with 50 single-part and 50 multi-part problems in each category. Using the same reference answers and scoring rubrics, we compare Qwen-2.5-VL-32B judgments against human expert annotations across answers, reasoning steps, and rendered figures. On mathematical verification, Qwen-2.5-VL-32B achieves $96.0\%$ agreement on Answer Correctness and $84.9\%$ point-wise agreement across all $1,027$ step-rubric milestones. On VLM figure quality assessment, it reaches $82.5\%$ agreement on mathematical consistency, $99.5\%$ on figure completeness, and $93.5\%$ on label readability, confirming reliable online reward supervision for D-GRPO.

\subsection{Human Correlation Study for Evaluation Pipeline}
To verify the robustness of our automated evaluation framework, we design a comprehensive human correlation study. We recruit a panel of 15 senior undergraduates from STEM fields to serve as expert annotators and randomly select a subset of 1,000 problems from our benchmark. For these problems, we collect 3,000 distinct responses generated by GPT-4.1, Gemini-2.5-Pro, and Claude-Sonnet-4. The annotators are each allocated 200 model outputs. Their task is twofold: first, to perform a binary verification of the Answer Correctness (AC), and second, to calculate the Process Score (PS) strictly following the established rubrics. The resulting metrics indicate a high degree of correlation between the human evaluators and our GPT-4.1-based automatic pipeline.

\begin{itemize}
    \item \textbf{Answer Correctness (AC):} We report a Cohen's $\kappa$ of $0.75$ and a Matthews Correlation Coefficient (MCC) of $0.75$. These statistical measures provide a more rigorous evaluation of binary classification than raw accuracy by adjusting for random chance and class imbalances.
    \item \textbf{Process Score (PS):} The continuous grading yields a Pearson correlation coefficient of $r = 0.72$ and a Spearman's rank correlation of $\rho = 0.70$. The Pearson metric confirms a solid linear relationship between human and machine scores, whereas the Spearman metric validates the consistency in the relative ranking of model performances.
\end{itemize}





\begin{table*}[!t]
\caption{
\textbf{Math-VR results.} PS and AC denote Process Score and Answer Correctness. VLM, LLM, and UM denote vision-language, large language, and unified models. A $\checkmark$ indicates that thinking was enabled. \colorbox{mycolor_blue}{Blue} and \colorbox{mycolor_yellow}{yellow} mark the best scores in the first and second groups, respectively. \textbf{Bold} scores are the best overall.
}\label{tab:main_result}
\centering
\renewcommand{\arraystretch}{1.1} 
\begin{tabular*}{\textwidth}{@{\extracolsep{\fill}}lccc*{3}{c@{\hspace{1.8em}}c}@{}}
\toprule
\multirow{2}{*}{\textbf{Model}} &
\multirow{2}{*}{\textbf{\# Params}} &
\multirow{2}{*}{\textbf{Type}} &
\multirow{2}{*}{\textbf{Think}} &
\multicolumn{2}{c}{\textbf{Text}} &
\multicolumn{2}{c}{\textbf{Multimodal}} &
\multicolumn{2}{c}{\textbf{Overall}} \\
\cmidrule(lr){5-6}
\cmidrule(lr){7-8}
\cmidrule(lr){9-10}
& & & & PS & AC & PS & AC & PS & AC \\
\midrule
\multicolumn{10}{c}{\textit{Closed-source Models and Open-source Models over 100B}}\\ 
\midrule
\textbf{GPT-4o\cite{GPT-4o}} & - & VLM & $\times$ & 34.6 & 5.7 & 27.6 & 3.4 & 30.4 & 4.3 \\
\textbf{GPT-4.1-nano\cite{GPT-4.1}}        & - & VLM & $\times$ & 45.9 & 13.1 & 33.6 & 6.4 & 38.5 & 9.1 \\
\textbf{GPT-4.1-mini\cite{GPT-4.1}}        & - & VLM & $\times$ & 62.0 & 33.3 & 58.6 & 33.3 & 60.0 & 33.3 \\
\textbf{GPT-4.1\cite{GPT-4.1}}             & - & VLM & $\times$ & 56.5 & 26.6 & 52.2 & 25.6 & 53.9 & 26.0 \\

\textbf{GPT-o3\cite{GPT-o3}} & - & VLM & $\checkmark$ & 72.9 & 52.9 & 78.6 & 63.7 & 76.4 & 59.4 \\
\textbf{Gemini-2.0-Flash\cite{Gemini-2.0}}    & - & VLM & $\times$ & 56.1 & 24.1 & 47.0 & 18.3 & 50.7 & 20.6 \\
\textbf{Gemini-2.5-Flash\cite{Gemini-2.5-flash}} & - & VLM & $\times$ & 70.9 & 44.6 & 75.5 & 57.5 & 73.7 & 52.3 \\
\textbf{Gemini-2.5-Flash\cite{Gemini-2.5-flash}} & - & VLM & $\checkmark$ & 77.5 & 57.0 & 79.0 & 62.9 & 78.4 & 60.5 \\
\textbf{Gemini-2.5-Pro\cite{Gemini-2.5-pro}}      & - & VLM & $\checkmark$ & \colorbox{mycolor_blue}{\textbf{77.9}} & \colorbox{mycolor_blue}{\textbf{58.7}} & \colorbox{mycolor_blue}{\textbf{82.8}} & \colorbox{mycolor_blue}{\textbf{68.7}} & \colorbox{mycolor_blue}{\textbf{80.8}} & \colorbox{mycolor_blue}{\textbf{64.7}} \\
\textbf{Nano Banana\cite{nano-banana}} & - & UM & $\times$ & 72.3 & 49.1 & 74.7 & 56.3 & 73.8 & 53.4  \\
\textbf{Seed-1.6-Thinking\cite{Seed1.6}}   & - & VLM & $\checkmark$ & 73.0 & 53.0 & 76.6 & 62.0 & 75.2 & 58.4 \\
\textbf{Claude-Sonnet-4\cite{claude-sonnet-4}}     & - & VLM & $\times$ & 60.9 & 31.5 & 53.4 & 25.8 & 56.4 & 28.1 \\
\textbf{GLM-4.5V\cite{hong2025glm}}            & 108B & VLM & $\checkmark$ & 70.5 & 48.0 & 69.1 & 50.6 & 69.7 & 49.6 \\
\textbf{Deepseek-R1\cite{guo2025deepseek}}  & 671B & LLM & $\checkmark$ & 69.9 & 49.5 & - & - & - & - \\
\midrule
\multicolumn{10}{c}{\textit{Open-source Models under 100B}}\\ \midrule

\textbf{Bagel\cite{deng2025emerging}} & 7B & UM & $\times$ & 32.9 & 8.5 & 24.0 & 7.0 & 27.6 & 7.6 \\
\textbf{Bagel-Zebra-CoT\cite{li2025zebra}} & 7B & UM & $\times$ & 41.5 & 13.9 & 29.1 & 7.6 & 34.1 & 10.1 \\
\textbf{InternVL-3.5-8B\cite{wang2025internvl3}} & 8B & VLM & $\times$ & 35.6 & 9.2 & 28.6 & 7.0 & 31.4 & 7.9       \\
\textbf{Gemma3\cite{team2025gemma}} & 27B & VLM & $\times$ & 50.8 & 19.2 & 40.8 & 14.1 & 44.8 & 16.1 \\
\textbf{Qwen-2.5-VL-3B\cite{bai2025qwen2}}  & 3B & VLM & $\times$ & 33.4 & 7.9 & 23.6 & 3.6 & 27.5 & 5.3 \\
\textbf{Qwen-2.5-VL-7B\cite{bai2025qwen2}}  & 7B & VLM & $\times$ & 18.0 & 4.5 & 11.0 & 2.0 & 13.8 & 3.0 \\
\textbf{Qwen-2.5-VL-32B\cite{bai2025qwen2}} & 32B & VLM & $\times$ & 36.9 & 10.6 & 31.5 & 9.6 & 33.7 & 10.0 \\
\textbf{Qwen-2.5-VL-72B\cite{bai2025qwen2}} & 72B & VLM & $\times$ & 44.6 & 15.3 & 38.2 & 12.7 & 40.8 & 13.7 \\
\midrule
\textbf{CodePlot-CoT} & 32B & VLM & $\times$ & 53.8 & 31.6 & 42.4 & 15.8 & 47.0 & 22.1 \\
$\Delta$ Over Base Model & & &  & +16.9 & +21.0 & +10.9 & +6.2 & +13.3 & +12.1 \\
\midrule
\textbf{CodePlot-CoT-R1} & 32B & VLM & $\times$ & \colorbox{mycolor_yellow}{57.2} & \colorbox{mycolor_yellow}{36.4} & \colorbox{mycolor_yellow}{46.5} & \colorbox{mycolor_yellow}{19.6} & \colorbox{mycolor_yellow}{50.8} & \colorbox{mycolor_yellow}{26.3} \\
$\Delta$ Over Base Model & & & & +20.3 & +25.8 & +15.0 & +10.0 & +17.1 & +16.3 \\
\bottomrule
\end{tabular*}
\end{table*}

\subsection{Benchmarking Models on Math-VR}
To rigorously evaluate our approach, we benchmark CodePlot-CoT and CodePlot-CoT-R1 against a broad spectrum of leading open-source and closed-source models, encompassing LLMs, VLMs, and UMs. We leverage 2,500 English-language questions from the Math-VR benchmark for evaluation, as summarized in Table~\ref{tab:main_result}. Note that conventional agent-plus-code pipelines are excluded from this analysis, primarily because they either demand external preliminary inputs or lack specialized tuning for mathematical logic.

Across all models, Gemini-2.5-Pro emerges as the top performer, securing the highest overall metrics (PS = 80.8, AC = 64.7). Our analysis also reveals a distinct advantage for ``thinking'' models, which leverage highly structured textual reasoning chains. Conversely, within the subset of standard (non-thinking) architectures, Nano Banana stands out. This success appears driven by its inherently robust visual reasoning ability rather than a reliance on text-only trajectories. Despite these capabilities, Answer Correctness across all closed-source models leaves considerable room for growth. The fact that even the strongest baseline, Gemini-2.5-Pro, fails on nearly a third of the dataset underscores a critical takeaway: merely scaling up model parameters or lengthening text-based reasoning chains is inadequate. Future progress fundamentally requires more reliable and precisely controllable mechanisms for visual reasoning.

These limitations become even more significant among open-source models under 100 billion parameters (\textit{e.g.}, Gemma, Qwen-2.5-VL-72B). Remaining constrained to text-only reasoning chains, these models generally yield poor Answer Correctness. Furthermore, efforts to implement ``thinking with images'' via direct image generation (\textit{e.g.}, Bagel-Zebra-CoT) offer only marginal performance boosts. Their effectiveness is severely bottlenecked by uncontrollable outputs and insufficient generation precision. In contrast, our code-driven methodology provides substantial gains. CodePlot-CoT improves upon its 32B base VLM by up to 21\% and comfortably surpasses the much larger Qwen-2.5-VL-72B across every evaluated metric. Building upon CodePlot-CoT, CodePlot-CoT-R1 achieves consistent further gains across both subsets, improving Text AC to 36.4\% and Multimodal AC to 19.6\%, and reaching 26.3\% overall AC and 50.8\% overall PS. Notably, CodePlot-CoT-R1 also surpasses the proprietary GPT-4.1 on overall AC (26.3\% vs. 26.0\%) and Text AC (36.4\% vs. 26.6\%), demonstrating that D-GRPO effectively unlocks stronger reasoning trajectories beyond static supervised imitation.

\subsection{Image-to-Code Converter Evaluation}
To rigorously benchmark the MatplotCode module, we conduct a comparative analysis against prominent baselines: FigCodifier-8B, GPT-o3, and Gemini-2.5-Pro (configured with its maximum thinking budget). We uniformly sample 1,000 diagrams from our dataset and task each model with converting the images into executable matplotlib scripts. Our evaluation methodology centers on two core criteria. First, we measure the Execution Success Rate, defined as the proportion of generated scripts that compile and run without runtime errors. Second, we assess Reconstruction Fidelity, a qualitative metric where GPT-4.1 acts as an impartial judge to determine which generated script yields a figure most visually consistent with the original input.

Both MatplotCode and FigCodifier-8B achieve a 100\% execution success rate, whereas GPT-o3 and Gemini-2.5-Pro reach only 79.6\% and 86.2\%, respectively, frequently producing incomplete or non-executable scripts on intricate geometric figures. In terms of reconstruction fidelity judged by GPT-4.1, MatplotCode is selected as the best match in 554 out of 1,000 test cases, outperforming Gemini-2.5-Pro (207), FigCodifier-8B (190), and GPT-o3 (49) by a wide margin. These results confirm the necessity of training a dedicated mathematical image-to-code converter to curate reliable supervised training data.

\subsection{Inference Efficiency and Paradigm Ablations}
We first evaluate the computational overhead of our code-driven visual reasoning loop on the 2,500 Math-VR test problems. CodePlot-CoT generates an average of 1.37 rendered figures per problem, using 820.9 code tokens per figure alongside 567.2 natural language reasoning tokens, for an average total length of 1,691.8 tokens per problem. After D-GRPO reinforcement learning, CodePlot-CoT-R1 refines its output to an average of 1.18 figures per problem, reducing per-problem code tokens by 15\% while expanding natural language reasoning by 19\%, for a compact total length of roughly 1,631 tokens that remains well below half of the 3,847.3 tokens produced by Qwen-2.5-VL-32B under text-only reasoning. Furthermore, local Python rendering takes less than one second per figure and consumes far fewer tokens per image than autoregressive pixel-generation models that often require 1,024 to 4,096 visual tokens.

\begin{table}[t]
    \centering
    \caption{Comparing our code-driven paradigm against text-only reasoning. Qwen-2.5-VL-32B-Text-Tune is fine-tuned on text-only CoT. The results demonstrate the significant performance gain from enabling code-based visual reasoning.}
    \resizebox{\linewidth}{!}{
    \begin{tabular}{c|cc|cc|cc}
    \toprule
    \multirow{2}{*}{\textbf{Ablation Setting}} & 
    \multicolumn{2}{c|}{\textbf{Text}} & 
    \multicolumn{2}{c|}{\textbf{Multimodal}} & 
    \multicolumn{2}{c}{\textbf{Overall}} \\
    \cmidrule(lr){2-7}
    & PS & AC & PS & AC & PS & AC \\
    \midrule
    Qwen-2.5-VL-32B & 36.9 & 10.6 & 31.5 & 9.6 & 33.7 & 10.0\\
    Qwen-2.5-VL-32B-Text-Tune & 50.4 & 27.7 & 38.7 & 12.8 & 43.4 & 18.8 \\
    CodePlot-CoT & \textbf{53.8} & \textbf{31.6} & \textbf{42.4} & \textbf{15.8} & \textbf{47.0} & \textbf{22.1} \\
    \bottomrule
    
    \end{tabular}}
    \label{abla_qwen}
\end{table}

\begin{table}
    \centering
    \caption{Comparing our code-driven paradigm against direct image generation VCoT. Bagel-Thinking-with-image is fine-tuned to generate direct image outputs in reasoning steps, while CodePlot-CoT-Bagel uses our code-generation paradigm. This validates the efficacy of our paradigm.}
    \resizebox{0.98\linewidth}{!}{
    \begin{tabular}{c|cc|cc|cc}
    \toprule
    \multirow{2}{*}{\textbf{Ablation Setting}} & 
    \multicolumn{2}{c|}{\textbf{Text}} & 
    \multicolumn{2}{c|}{\textbf{Multimodal}} & 
    \multicolumn{2}{c}{\textbf{Overall}} \\
    \cmidrule(lr){2-7}
    & PS & AC & PS & AC & PS & AC \\
    \midrule
    Bagel & 32.9 & 8.5 & 24.0 & 7.0 & 27.6 & 7.6 \\
    Bagel-Thinking-with-image & 40.3 & 10.1 & 28.4 & 8.3 & 33.2 & 9.0 \\
    CodePlot-CoT-Bagel & \textbf{43.1} & \textbf{11.9} & \textbf{31.1} & \textbf{10.2} & \textbf{35.9} & \textbf{10.9} \\
    \bottomrule
    \end{tabular}}
    \label{abla_bagel}
\end{table}

We next conduct two controlled ablations to validate our core representation choice. First, we remove all intermediate images and code from our training solutions and fine-tune the same base model purely on textual reasoning (Qwen-2.5-VL-32B-Text-Tune). As shown in Table~\ref{abla_qwen}, removing code-driven visual thoughts causes a clear drop on both Text and Multimodal subsets. Second, on the unified model Bagel, we compare direct pixel-level interleaved generation (Bagel-Thinking-with-image) against our code-generation paradigm (CodePlot-CoT-Bagel) trained on the same problems. Table~\ref{abla_bagel} shows that programmatic plotting consistently outperforms direct image synthesis, confirming its superior geometric precision.

\begin{figure*}[t]
    \centering
    \includegraphics[width=\linewidth]{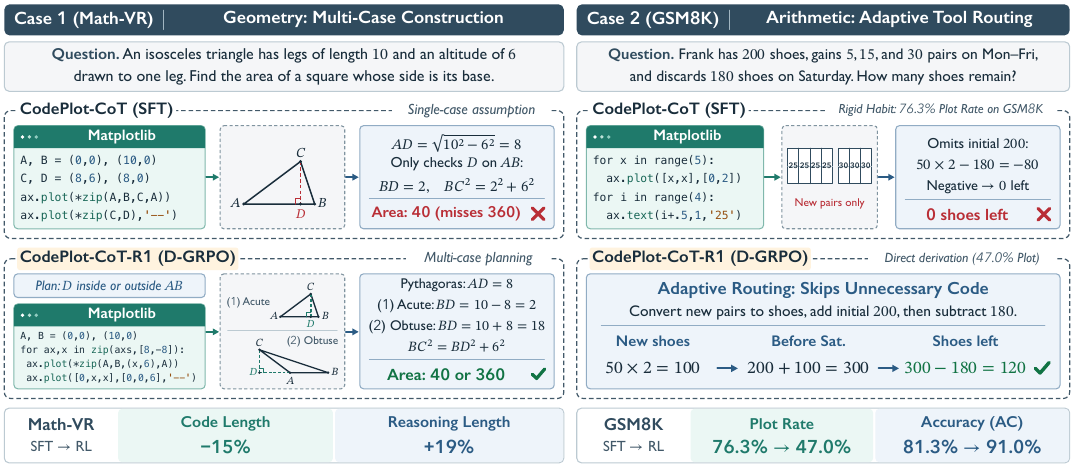}
    \caption{\textbf{Comparison of problem-solving behaviors between CodePlot-CoT and CodePlot-CoT-R1 on real benchmark examples.} Left (Math-VR): CodePlot-CoT-R1 plans multi-case geometric configurations in text and constructs both acute and obtuse diagrams to avoid missing solutions, using shorter plotting code and deeper reasoning. Right (GSM8K): CodePlot-CoT-R1 skips unnecessary plotting on elementary arithmetic, avoiding incomplete visual representations and improving accuracy.}
    \label{fig:behavioral_shift_cases}
\end{figure*}

\subsection{Ablation Studies on D-GRPO and Reward Design}
\label{sec:exp_rl_ablation}

\begin{table}[t]
    \centering
    \caption{Ablation studies on D-GRPO optimization and decoupled reward design on Math-VR. Render Fail denotes the percentage of generated scripts that fail execution.}
    \footnotesize
    \setlength{\tabcolsep}{2pt}
    \renewcommand{\arraystretch}{1.15}
    \begin{tabular*}{\linewidth}{@{\extracolsep{\fill}}lccc@{}}
    \toprule
    \textbf{Training Variant} & \textbf{PS} & \textbf{AC} & \textbf{Render Fail (\%)} \\
    \midrule
    CodePlot-CoT (SFT) & 47.0 & 22.1 & 0.2 \\
    + Uniform GRPO & 43.8 & 18.9 & 4.0 \\
    w/o Gradient Reweighting & 48.9 & 24.1 & 0.3 \\
    w/o Decoupled KL & 49.4 & 24.7 & 1.2 \\
    w/o Figure Reward ($\alpha_{\mathrm{fig}}=0$) & 48.5 & 23.8 & 0.2 \\
    w/o Variance Floor ($\sigma_{\min}=0$) & 49.3 & 24.8 & 0.3 \\
    \midrule
    \textbf{CodePlot-CoT-R1 (Full D-GRPO)} & \textbf{50.8} & \textbf{26.3} & \textbf{0.1} \\
    \bottomrule
    \end{tabular*}
    \label{tab:rl_ablation}
    \vspace{-12pt}
\end{table}

All RL variants in Table~\ref{tab:rl_ablation} use the same problem pool and follow the training setup in Section~\ref{sec:rl_setup}, varying only the components under study. Applying the Uniform GRPO baseline in Eq.~(\ref{eq:grpo}) to CodePlot-CoT increases the render failure rate to $4.0\%$ and reduces AC to $18.9\%$. Isolating the two optimization mechanisms further clarifies their complementary roles. Removing gradient reweighting while retaining decoupled KL keeps the render failure rate low at $0.3\%$, but lowers AC from $26.3\%$ to $24.1\%$ and PS from $50.8$ to $48.9$. Conversely, removing decoupled KL in favor of a single uniform KL weight preserves reasoning exploration to reach $24.7\%$ AC and $49.4$ PS, but fails to tightly anchor plotting code to the reference policy, causing execution failures to rise twelvefold from $0.1\%$ to $1.2\%$. On the reward side, removing VLM figure quality supervision with $\alpha_{\mathrm{fig}}=0$ leaves inaccurate or poorly formatted diagrams unpenalized when final answers are guessed correctly, lowering AC from $26.3\%$ to $23.8\%$, whereas routing $\bar{r}_{\mathrm{fig}}$ exclusively to $\mathcal{T}_i^{\mathrm{code}}$ improves diagram fidelity and downstream reasoning without distracting text deduction. Finally, removing the standard-deviation floor with $\sigma_{\min}=0$ overly magnifies minor partial-score differences on all-wrong multi-part groups, reducing AC to $24.8\%$ and confirming the benefit of stabilized credit assignment on hard multi-step problems.

\subsection{Generalization to General Math Benchmarks and Behavioral Shifts}
\label{sec:exp_pattern_shift}

\begin{table}[t]
    \centering
    \caption{Comparison of accuracy and plotting rates (\%) between CodePlot-CoT and CodePlot-CoT-R1 on general mathematical benchmarks MathVision-mini and GSM8K.}
    \resizebox{0.92\linewidth}{!}{
    \begin{tabular}{l|cc|cc}
    \toprule
    \multirow{2}{*}{\textbf{Model}} & \multicolumn{2}{c|}{\textbf{MathVision-mini}} & \multicolumn{2}{c}{\textbf{GSM8K}} \\
    \cmidrule(lr){2-5}
    & AC & Plot\% & AC & Plot\% \\
    \midrule
    CodePlot-CoT (SFT) & 23.4 & 89.1 & 81.3 & 76.3 \\
    \textbf{CodePlot-CoT-R1 (D-GRPO)} & \textbf{31.6} & 69.1 & \textbf{91.0} & 47.0 \\
    \midrule
    $\Delta$ Over SFT & \textbf{+8.2} & -20.0 & \textbf{+9.7} & -29.3 \\
    \bottomrule
    \end{tabular}}
    \label{tab:generalization_shift}
\end{table}

Beyond improving performance on visual-reasoning problems in Math-VR, D-GRPO substantially reshapes the model's problem-solving habits and strengthens generalization to general mathematical benchmarks where auxiliary plotting is often unnecessary, as shown in Table~\ref{tab:generalization_shift} and Figure~\ref{fig:behavioral_shift_cases}. Because nearly all SFT training demonstrations include figures, CodePlot-CoT develops a mechanical habit of invoking Matplotlib regardless of task demands. On GSM8K grade-school arithmetic word problems, it writes plotting scripts on $76.3\%$ of inputs even though charts offer no mathematical benefit and incomplete diagrams can omit key quantities and mislead calculations (Figure~\ref{fig:behavioral_shift_cases}, right); similarly, on MathVision-mini where not every question requires visual reasoning, it still attempts to redraw the given figure in code and invoke code plotting on $89.1\%$ of problems, often distorting the original visual conditions. Under D-GRPO, because reasoning tokens receive no artificial bonus for invoking code, CodePlot-CoT-R1 learns to invoke plotting selectively: on GSM8K, the plotting rate drops from $76.3\%$ to $47.0\%$, average output length shrinks by roughly $28\%$, and accuracy rises by $9.7\%$ to $91.0\%$; on MathVision-mini, the model relies directly on the input image when no extra construction is needed, reducing the plotting rate to $69.1\%$ while VLM figure quality supervision lifts accuracy from $23.4\%$ to $31.6\%$. Meanwhile, on Math-VR where spatial construction is essential, the model maintains a high $92.7\%$ plotting rate.

On Math-VR problems that require visual aids, comparing generated trajectories before and after RL further reveals a clear shift from lengthy boilerplate plotting toward purposeful visual thinking. Whereas CodePlot-CoT responses devote roughly $65\%$ of generated tokens to styling and coordinate commands while keeping text derivations brief, D-GRPO reduces average per-problem plotting code length by $15\%$ and expands natural language mathematical reasoning by $19\%$. In practice, CodePlot-CoT-R1 plans key geometric constructions in text prior to invoking \texttt{<|code\_start|>}, such as introducing auxiliary lines or plotting both acute and obtuse configurations on unillustrated problems to avoid missing solutions (Figure~\ref{fig:behavioral_shift_cases}, left), and then carries out complete step-by-step derivations after observing the rendered plot. At the same time, decoupled regularization and figure quality scoring eliminate the repetitive multi-figure loops occasionally seen before RL, converging cleanly to one or two purposeful diagrams per problem.

\begin{figure}[!htb]
\centering
\begin{tcolorbox}[colframe=black, colback=white!20, arc=3mm, boxrule=0.45mm, left=2mm, right=2mm, top=1.5mm, bottom=1.5mm, width=\linewidth]
\small\setlength{\baselineskip}{10pt}
\textbf{Question:} If the diagonals of a quadrilateral are equal, then the quadrilateral formed by sequentially connecting the midpoints of its sides must be \underline{\hspace{1.1cm}}.\par\vspace{2pt}
A.\ Trapezoid \hfill B.\ Rectangle \hfill C.\ Rhombus \hfill D.\ Square

\vspace{2.5pt}{\color{black!22}\hrule height 0.35pt}\vspace{2.5pt}

\textbf{Analysis:} Given that the diagonals of the quadrilateral are equal, by the Midline Theorem of triangles, it follows that all four sides of the resulting quadrilateral are equal, so the quadrilateral formed is a rhombus.\par\vspace{2pt}
\begin{minipage}[c]{0.63\linewidth}
As shown in the figure, $AC = BD$, and $E, F, G, H$ are the midpoints of segments $AB, BC, CD$, and $AD$, respectively. Since $EH$ and $FG$ are the midlines of $\triangle ABD$ and $\triangle BCD$, respectively, and $EF$ and $HG$ are the midlines of $\triangle ABC$ and $\triangle ACD$, respectively, $EH = FG = \frac{1}{2}BD$ and $EF = HG = \frac{1}{2}AC$. Since $AC = BD$, $EH = FG = EF = HG$. Therefore, quadrilateral $EFGH$ is a rhombus. Thus, the answer is \textbf{C}.
\end{minipage}\hfill
\begin{minipage}[c]{0.34\linewidth}
\centering
\includegraphics[width=\linewidth, trim=35bp 43bp 32bp 32bp, clip]{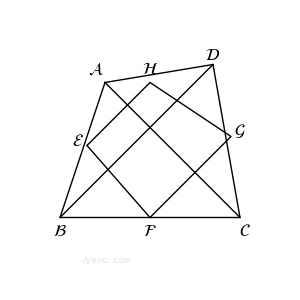}
\end{minipage}
\end{tcolorbox}
\caption{Limitation example of our model. The model selects the correct answer on this Math-VR problem but places $H$ slightly off segment $AD$.}
\label{fig:limit}
\end{figure}

\subsection{Limitations}
\label{sec:limitations}

Limited by the scale of its training data and its model capacity, MatplotCode can struggle to reproduce complex diagrams accurately. When generating plots, the model specifies point coordinates directly in Python, so the produced plot may not exactly satisfy geometric constraints such as collinearity or equal distances. As shown in Figure~\ref{fig:limit}, when solving a midpoint-quadrilateral problem with $AC = BD$, the model correctly identifies $EFGH$ as a rhombus but places midpoint $H$ slightly off segment $AD$ in the rendered plot. While VLM figure-quality rewards largely suppress severe plotting defects, integrating symbolic geometry solvers to enforce strict incidence relations remains a promising avenue for future work.

\section{Conclusion}
In this work, we present CodePlot-CoT-R1, a reinforced code-driven chain-of-thought framework that enables vision-language models to think with images in mathematical reasoning. By representing visual thoughts as executable Python plotting scripts rather than raw pixels, our approach achieves precise and verifiable geometric construction. To build this framework, we construct the large-scale bilingual Math-VR dataset and benchmark, and pair supervised fine-tuning via MatplotCode with reinforcement learning via Decoupled Group Relative Policy Optimization (D-GRPO). By applying separate gradient weights and KL constraints to flexible mathematical reasoning and rigid plotting code alongside decoupled mathematical and figure-quality rewards, D-GRPO preserves diagram fidelity and execution reliability while teaching the model when to plot and how to reason more deeply. Extensive experiments and ablations validate the effectiveness and generalization of CodePlot-CoT-R1. In future work, we plan to further improve image-to-code fidelity on intricate function graphs and extend decoupled reinforcement learning to broader scientific and engineering diagram domains.

\IEEEtriggeratref{36}
\bibliographystyle{IEEEtran}
\bibliography{ref}
\end{document}